\documentclass[conference]{IEEEtran}
\IEEEoverridecommandlockouts
\usepackage{cite}
\usepackage{amsmath,amssymb}
\usepackage{graphicx}
\usepackage{booktabs}
\usepackage{xcolor}
\usepackage{url}
\usepackage{multirow}
\usepackage{balance}

\def\IEEEbibitemsep{0pt plus 0.5pt}
\begin{document}

\title{Attributing Connected-Vehicle Request Value\\
Beyond Queue Adaptation in RL Signal Control}

\author{\IEEEauthorblockN{An Xu}
\IEEEauthorblockA{\textit{School of Transportation Science} \\
\textit{and Engineering} \\
\textit{Harbin Institute of Technology}\\
Harbin 150090, China \\
AnX.RTL2324@tum-asia.edu.sg}
\and
\IEEEauthorblockN{Zekai Jin}
\IEEEauthorblockA{\textit{Department of Civil Engineering} \\
\textit{McGill University}\\
Montreal, QC H3A0C3, Canada \\
zekai.jin@mail.mcgill.ca}
\and
\IEEEauthorblockN{Yunfei Yin\thanks{This work was supported in part by the National Natural Science Foundation of China (No. 62673168 and 62303134) and the Fundamental Research Funds for the Central Universities (XNJKKGYDJ2024012). Corresponding author: Yunfei Yin (yunfeiyin@hit.edu.cn).}}
\IEEEauthorblockA{\textit{School of Transportation Science} \\
\textit{and Engineering} \\
\textit{Harbin Institute of Technology}\\
Harbin 150090, China \\
yunfeiyin@hit.edu.cn}
}

\maketitle

\begingroup
\renewcommand\thefootnote{}
\footnotetext{\copyright~2027 IEEE. Personal use of this material is permitted. Permission from IEEE must be obtained for all other uses, in any current or future media, including reprinting/republishing this material for advertising or promotional purposes, creating new collective works, for resale or redistribution to servers or lists, or reuse of any copyrighted component of this work in other works.}
\endgroup

\begin{abstract}
Adding a communication channel to a learned controller does not
establish that the channel caused the observed gain.
In connected-vehicle signal control, request information often enters
both the policy state and the training reward, while queue feedback
already provides a strong adaptive signal.
A $2{\times}2$ factorial experiment separates request-state visibility
from request-reward shaping at a four-approach SUMO
intersection~\cite{Lopez2018SUMO}.
Four matched DQN variants are tested across three demand levels, seven
penetration rates, five training seeds, and ten traffic seeds.
Queue-only DQN outperforms fixed-time, actuated, and max-pressure
control in all 63 simultaneous baseline contrasts.
By contrast, every simultaneous interval for the 63 request-related
state, reward, and interaction effects crosses zero.
Six Holm-adjusted local state effects span positive and negative
estimates across the demand--penetration grid, while request approval shifts by 22.5--25.7
percentage points without a stable queue benefit.
The resulting separation between information, incentive, and behavior
shows why communication value must be measured beyond the adaptive
state already available to the controller.
\end{abstract}


\section{Introduction}
Traffic signal preemption and priority are widely used to provide
preferential treatment to designated vehicle
classes~\cite{FHWA1999EVP, NTCIP1211}.
Emergency response vehicles can trigger signal
preemption~\cite{FHWA1999EVP}, while transit and commercial vehicles may
receive conditional priority~\cite{NTCIP1211}.
Recent connected-vehicle standards define interoperable message
interfaces for priority and preemption requests between vehicles and
connected intersections~\cite{SAEJ2945B2025}.
Earlier work has evaluated priority requests from ordinary connected
vehicles and conflicting transit requests under different operational
objectives~\cite{Gende2016CVPriority,Long2022ConnectedTSP}.
Partial connected-vehicle trajectories can also reconstruct traffic
state or support learned signal policies under incomplete penetration
\cite{AlIslam2020PartialCV,Mo2022CVLight,Li2024CAVLight,
Wang2024LowPenTrajectory}.
Adaptive controllers already react to traffic through
local queue measurements without request inputs~\cite{Abdulhai2003,
Noaeen2022, Wei2018IntelliLight, Wei2019PressLight}.
An improvement over fixed-time control can therefore arise from queue
adaptation rather than from the added communication channel.

This attribution problem extends beyond traffic control. Whenever an
auxiliary signal enters both a learned policy and its objective, an
aggregate performance difference mixes information value with the
incentive created during training. Request-aware traffic controllers
commonly design these mechanisms together~\cite{Long2022ConnectedTSP,
Mo2022CVLight,Li2024CAVLight}, and conventional comparisons
do not recover their separate effects. Even the Full-minus-Queue-only
contrast identifies only the sum of the average state and reward
effects; it cannot recover either effect or their non-additivity.
Training randomness creates additional noise: a single trained model
can exaggerate or invert a modest effect~\cite{Henderson2018,
Agarwal2021, Shi2024RGLight}.
Sweeping the penetration rate also changes vehicle car-following
behavior, not just information availability~\cite{Talebpour2016}.
The analysis therefore separates request-state visibility from
request-reward shaping in a controlled $2{\times}2$ experiment.

Four matched DQN variants~\cite{Mnih2015} share a network architecture,
action shield, 10-dimensional state vector, and traffic realizations at
a stylized four-approach intersection in SUMO.
Here, the requests serve as advisory hold/switch cues from ordinary
connected vehicles rather than emergency preemption commands.
Evaluation spans five training seeds, ten traffic seeds,
three demand levels, and seven penetration rates, totaling 4{,}830
simulation runs.
Three conventional baselines---fixed-time, actuated, and
max-pressure---anchor the performance comparison under a separate
simultaneous-inference set.
All 63 baseline contrasts favor Queue-only DQN, whereas all 63
simultaneous request-effect intervals cross zero.
The local request-state effects that survive Holm adjustment change
direction across operating conditions, and request approval can change
without a corresponding queue reduction.
The central result is thus not another controller ranking: it is an
attribution of performance, information, and incentive within a learned
traffic controller.

\section{System and Factorial Design}
\begin{figure*}[t]
\centering
\includegraphics[width=0.73\textwidth]{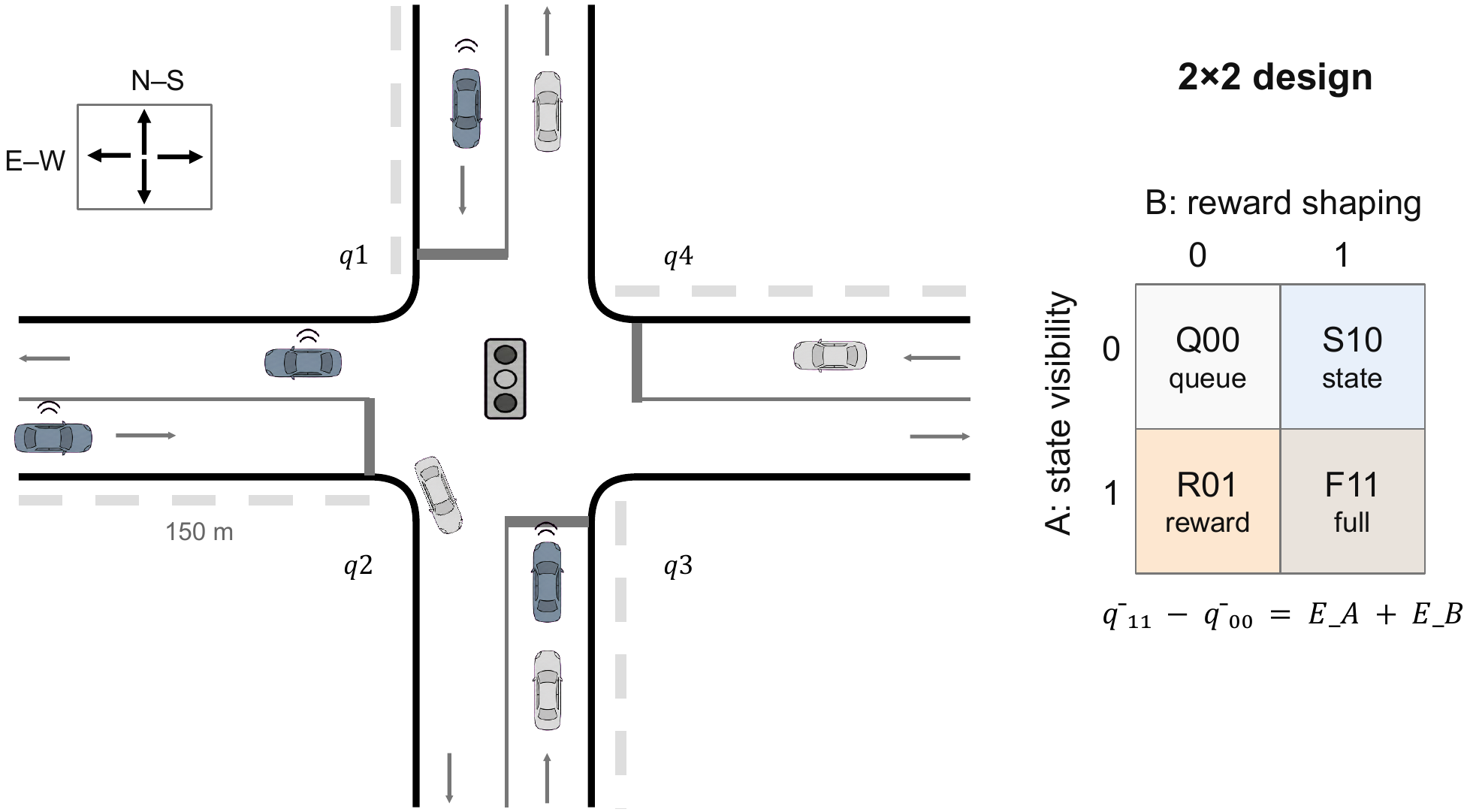}
\caption{Test setting and factorial design.
Left: four-approach SUMO intersection with north--south and east--west phases, a 150\,m connected-vehicle eligibility range, and incoming-lane halting counts $q_1$--$q_4$.
Right: the $2{\times}2$ variants formed by request-state visibility (factor~$A$) and request-reward shaping (factor~$B$), together with the diagonal identity $\bar{q}_{11}-\bar{q}_{00}=E_A+E_B$.}
\label{fig:setup_factorial}
\end{figure*}

The test network is a stylized four-approach signalized
intersection modeled in SUMO~\cite{Lopez2018SUMO} with two signal
phases (Fig.~\ref{fig:setup_factorial}, left).
The fixed-time plan uses a 59\,s cycle with two 20\,s green phases and
19\,s of clearance and transition intervals.
All adaptive controllers use a 1\,s decision interval and follow the
same clearance sequence with 10--20\,s green bounds.
Traffic demand scales a base flow of 1{,}000\,veh/h by factors
$\{0.7, 1.0, 1.3\}$.
The evaluation covers seven connected-vehicle penetration rates:
$\{0, 5, 10, 20, 50, 80, 100\}\%$.
Connected and human-driven vehicles use distinct car-following parameters.
Three conventional baselines serve as performance anchors: fixed-time,
actuated, and max-pressure~\cite{Varaiya2013}.
The actuated controller monitors a 40\,m detection zone on served
approaches, extending green by 1\,s while vehicles are detected until
hitting maximum green.
The max-pressure baseline monitors halting vehicles on incoming lanes
and switches when opposing queue pressure exceeds served pressure after
minimum green.
For this isolated intersection, pressure is computed from competing
incoming halting queues because no downstream spillback is modeled.
All baselines run on the same traffic seeds and signal constraints as
the DQN policies, but none receives request data.

\begin{figure*}[t]
\centering
\includegraphics[width=0.73\textwidth]{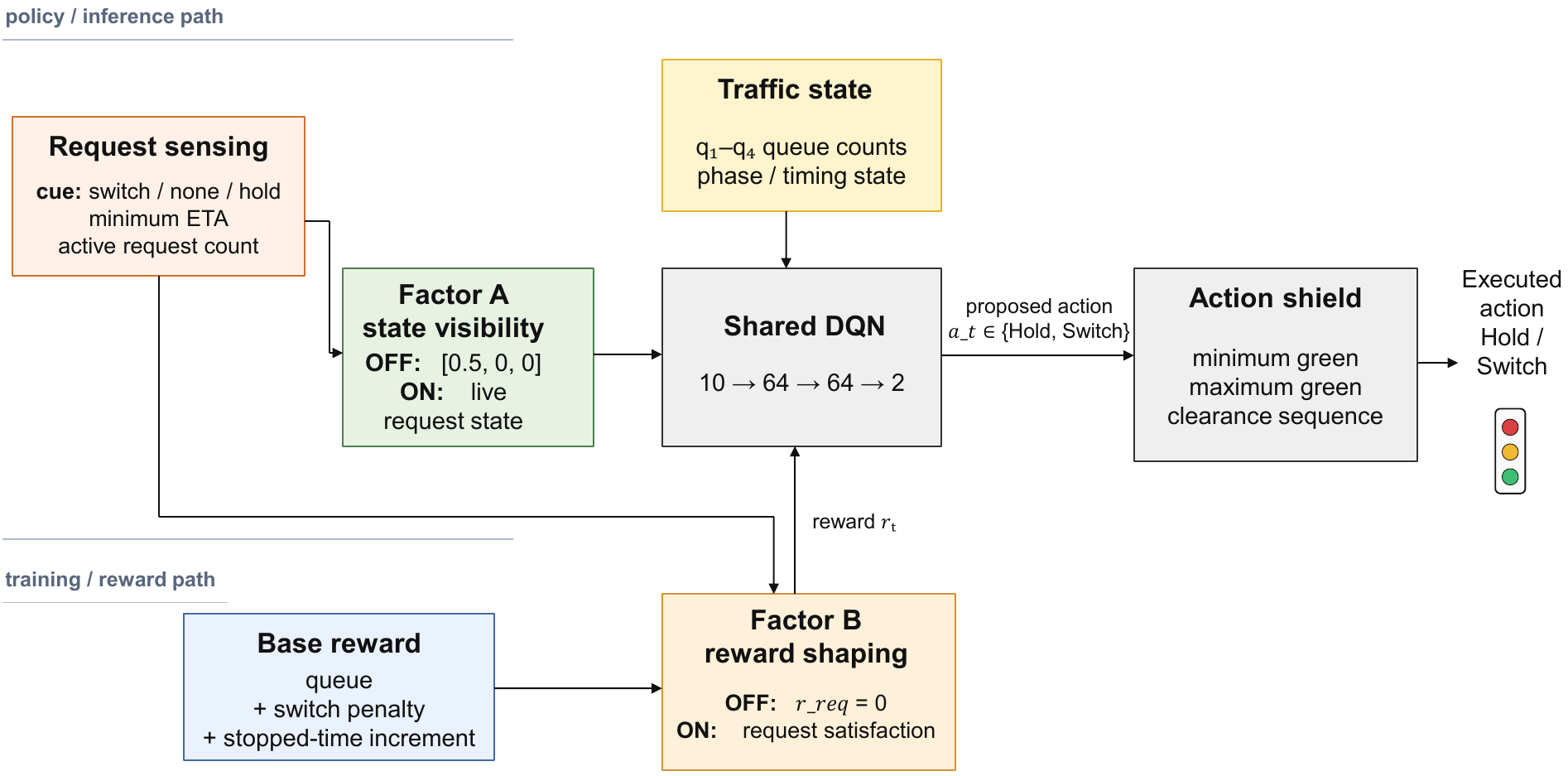}
\caption{Shared DQN and independently gated request pathways.
Traffic state and factor~$A$ form the 10-dimensional policy input to the shared $10$--$64$--$64$--$2$ DQN.
Factor~$B$ controls the request-satisfaction term in the training reward.
The common action shield applies minimum-green, maximum-green, and clearance constraints before executing hold or switch actions.}
\label{fig:dqn_pathways}
\end{figure*}

Each DQN variant observes a 10-dimensional state vector: two one-hot
phase indicators, normalized elapsed green time, normalized queue
counts on the four incoming approaches ($q_1$--$q_4$), normalized
request cue (switch/none/hold), normalized minimum estimated time of
arrival (ETA), and normalized active request count.
Factor~$A$ (state visibility) controls whether the policy sees the three
request features: when $A{=}0$, they are replaced by a neutral
placeholder $[0.5, 0, 0]$; when $A{=}1$, the policy sees live request
values.
Factor~$B$ (reward shaping) controls the request bonus in the training
reward.
The base reward is $r_{\text{base}} = -(Q_{\text{total}} + 2\,\mathbf{1}_{\text{switch}} + 0.5\,\Delta t_{\text{stop}})$,
penalizing total incoming queue, phase switches ($w{=}2$), and interval
stopped time in seconds ($w{=}0.5$).
When $B{=}1$, a request-satisfaction term with weight~1 ($r_{\text{req}} \in \{-1, 0, +1\}$)
is added; when $B{=}0$, this term is omitted.
Fig.~\ref{fig:dqn_pathways} illustrates the resulting inference and
training-feedback paths.

A connected vehicle becomes eligible on an incoming lane within 150\,m
of the stop line.
The nearest eligible vehicle on each lane is selected, with estimated
arrival time $\text{ETA}=d/\max(v,\,2\;\text{m/s})$.
Here $d$ is the remaining distance to the stop line, and the speed floor
prevents inflated values for queued vehicles.
The candidate with the smallest ETA across all lanes sets the request
cue: a \emph{hold} request ($+1$) is generated when the vehicle's phase
is green, $\text{ETA}\leq6$\,s, and ETA exceeds the remaining green time;
a \emph{switch} request ($-1$) is generated if the desired phase is red,
$\text{ETA}\leq6$\,s, and minimum green has elapsed; otherwise no
request is issued ($0$).
Switch, none, and hold cues normalize to $0$, $0.5$, and $1$.
ETA is normalized by 20\,s, and the candidate count (at most 4) by 4.
When $B{=}1$, holding green for a hold request yields $+1$ if maximum
green is not exceeded, and $-1$ otherwise.
Switching for a switch request yields $+1$, and $-1$ otherwise.
With no active request, the reward term is zero.

The two factors define four variants (Fig.~\ref{fig:setup_factorial}, right):
$\text{Q}_{00}$ (Queue-only, $A{=}0, B{=}0$),
$\text{S}_{10}$ (State-only, $A{=}1, B{=}0$),
$\text{R}_{01}$ (Reward-only, $A{=}0, B{=}1$), and
$\text{F}_{11}$ (Full, $A{=}1, B{=}1$).
Here, $\text{R}_{01}$ serves as an experimental intervention to isolate
the training-time contribution of request-dependent reward shaping
without request-state visibility, rather than a proposed deployable
controller.
In each cell, let $\bar{q}_{ab}$ denote the mean time-average queue for
variant $(A{=}a, B{=}b)$.
The factorial estimands are:
\begin{align}
E_A &= \tfrac{1}{2}\bigl[(\bar{q}_{10}{-}\bar{q}_{00})+(\bar{q}_{11}{-}\bar{q}_{01})\bigr], \label{eq:EA} \\
E_B &= \tfrac{1}{2}\bigl[(\bar{q}_{01}{-}\bar{q}_{00})+(\bar{q}_{11}{-}\bar{q}_{10})\bigr], \label{eq:EB} \\
I_{AB} &= \bar{q}_{11}{-}\bar{q}_{10}{-}\bar{q}_{01}+\bar{q}_{00}. \label{eq:IAB}
\end{align}
Equations~\eqref{eq:EA} and~\eqref{eq:EB} give the diagonal identity:
\begin{equation}
\bar{q}_{11} - \bar{q}_{00} = E_A + E_B. \label{eq:diagonal}
\end{equation}
The diagonal difference $\bar{q}_{11} - \bar{q}_{00}$ equals the sum of
the two average main effects.
It cannot identify $E_A$, $E_B$, or the interaction $I_{AB}$
individually.
Negative estimates indicate lower queues.
Each configuration is trained independently, so the contrasts compare
complete learned policies.

\section{Experimental Setup}
All four variants are trained under nominal demand ($d{=}1.0$) and 20\%
penetration.
Thus, the cross-condition results characterize how request effects transfer
across evaluation conditions for policies trained at the common nominal
condition, rather than effects from condition-specific retraining.
The network has two hidden layers of 64 units with ReLU activations.
Training uses Adam with learning rate $10^{-3}$, discount factor
$\gamma{=}0.99$, a replay buffer of 50{,}000 transitions, batch size 64,
and an $\varepsilon$-greedy schedule decaying from $1.0$ to $0.05$ over
30{,}000 steps.
Target networks update every 1{,}000 steps.
Each variant is trained across five seeds for 20 episodes of 3{,}600\,s,
producing 20 policies.
The final episode-20 checkpoint is used without post-hoc selection.
Each policy is evaluated on 21 demand--penetration cells across 10
traffic seeds, yielding $20\times21\times10=4{,}200$ DQN evaluations.
Three conventional baselines add $3\times21\times10=630$ evaluations,
giving 4{,}830 runs in total.

The primary metric is time-average queue length.
Secondary metrics include average stop time, average travel time per
vehicle, completed vehicles, and phase switches.
Both policy training and traffic realizations are stochastic.
Uncertainty is estimated with a shared-index crossed
bootstrap~\cite{Owen2007}.
Training-seed and traffic-seed indices are resampled independently and
applied jointly across all variants and cells, preserving the paired
structure.
The bootstrap uses 50{,}000 replicates.

Two separate 63-member simultaneous-inference sets cover the primary
request effects ($21\text{ cells}\times3\text{ estimands } E_A, E_B,
I_{AB}$) and the baseline anchors ($21\text{ cells}\times3\text{ baseline
contrasts}$).
Simultaneous confidence intervals use the joint maximum absolute
deviation within each set.
Pointwise 95\% bootstrap intervals describe local cell patterns.
Holm-adjusted $p$-values~\cite{Holm1979} provide a secondary
multiplicity-adjusted analysis of individual cells.
Leave-one-training-seed-out contrasts measure dependence on training
realization.
A secondary analysis measures request approval---the fraction of
generated requests matched by the executed action---across the 18
nonzero-penetration cells.
An interval crossing zero does not establish an effect at its reported
simultaneous or pointwise level.

\section{Results}
\begin{figure*}[t]
\centering
\includegraphics[width=0.95\textwidth]{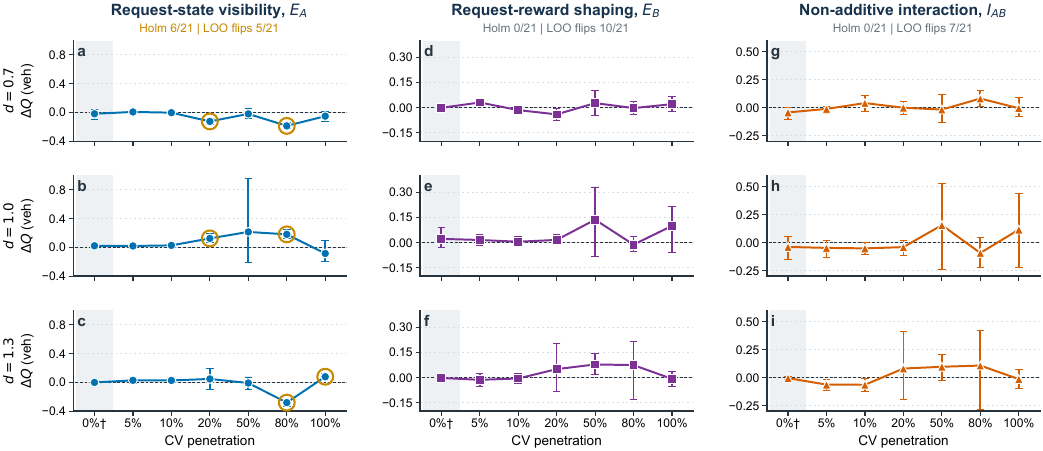}
\caption{Factorial request effects on time-averaged network queue in nine small multiples.
Columns show request-state visibility $E_A$ [(a)--(c)], request-reward shaping $E_B$ [(d)--(f)], and non-additive interaction $I_{AB}$ [(g)--(i)]; rows correspond to $d{=}0.7$, $1.0$, and $1.3$.
Each panel traces seven penetration conditions for one demand level; whiskers are pointwise 95\% bootstrap intervals.
Gold rings mark the six Holm-adjusted state-effect cells. Grey shading marks $0\%$: no live requests occur, so contrasts arise from independent training histories.
Y-limits are shared within an effect column but differ across columns.
Negative effects indicate lower queue; all 63 simultaneous intervals cross zero.}
\label{fig:factorial_effects}
\end{figure*}

\begin{table}[t]
\centering
\caption{Performance-Anchor and Factorial Request Contrasts}
\label{tab:evidence}
\smallskip
\scriptsize
\setlength{\tabcolsep}{1.2pt}
\begin{tabular}{@{}lcccc@{}}
\toprule
\textbf{Contrast /} & \textbf{$\Delta Q$ range} & \textbf{Simult.} & \textbf{Relative reduction /} & \textbf{Seed} \\
\textbf{component}  & \textbf{(veh)}            & \textbf{support} & \textbf{Local pattern}        & \textbf{flips} \\
\midrule
$\text{Q}_{00}$ vs.\ fixed     & [$-$0.75, $-$0.28] & 21/21 & 13.4--25.6\% red. & ---  \\
$\text{Q}_{00}$ vs.\ actuated  & [$-$1.36, $-$0.35] & 21/21 & 13.7--36.9\% red. & ---  \\
$\text{Q}_{00}$ vs.\ max-pr.   & [$-$0.89, $-$0.35] & 21/21 & 14.2--29.0\% red. & ---  \\
\midrule
$E_A$ (state)       & [$-$0.28, +0.21] & 0/21 & 3 lower / 3 higher / 15 cross 0 & 5/21 \\
$E_B$ (reward)      & [$-$0.04, +0.14] & 0/21 & 1 lower / 2 higher / 18 cross 0 & 10/21 \\
$I_{AB}$ (inter.)   & [$-$0.09, +0.16] & 0/21 & 3 lower / 1 higher / 17 cross 0 & 7/21 \\
\bottomrule
\end{tabular}
\\[3pt]
\raggedright
\scriptsize
\textit{Notes.}
Lower $\Delta Q$ is better. The two blocks use separate 63-member simultaneous-inference sets.
All 63 anchor intervals exclude zero (largest upper bound $-0.134$\,veh); all 63 request intervals cross zero.
Six $E_A$ cells retain nonzero effects after Holm adjustment.
Seed flips count cells whose contrast changes sign after one training seed is omitted.
Exploratory request-approval effects (18 nonzero-penetration cells): $E_A = -25.7$\,pp ($[-34.4, -16.6]$), $E_B = +23.9$\,pp ($[+14.7, +32.3]$), $I_{AB} = +22.5$\,pp ($[+3.8, +41.9]$).
\end{table}

Queue-only DQN outperforms all three conventional baselines across the
entire test grid (Table~\ref{tab:evidence}, top rows).
Across the 63 baseline contrasts, all simultaneous intervals
remain below zero, with the largest upper bound at $-0.134$~vehicles.
Queue-only DQN reduces mean queue by $13.4\%$--$25.6\%$ relative to
fixed-time control ($\Delta Q \in [-0.75, -0.28]$~veh),
$13.7\%$--$36.9\%$ relative to actuated control ($-1.36$ to
$-0.35$~veh), and $14.2\%$--$29.0\%$ relative to max-pressure control
($-0.89$ to $-0.35$~veh).
The relevant counterfactual for request value is therefore Queue-only
DQN, not a non-adaptive controller.

Request-state inputs produce the clearest local variation
(Fig.~\ref{fig:factorial_effects}(a)--(c) and Table~\ref{tab:evidence}).
$E_A$ estimates range from $-0.28$ to $+0.21$~vehicles.
Pointwise intervals fall below zero in three cells and above zero in
three others; the remaining 15 cross zero.
The same six cells retain nonzero effects after Holm adjustment, but
their signs change across demand levels.
In the evaluated low-demand cells ($d{=}0.7$), request-state inputs reduce
queues at 20\% penetration (estimate $-0.125$, pointwise CI $[-0.173, -0.083]$)
and 80\% penetration ($-0.187$, $[-0.228, -0.145]$).
At nominal demand ($d{=}1.0$), the same inputs increase queues at 20\%
($+0.125$, $[0.063, 0.196]$) and 80\% ($+0.181$, $[0.119, 0.248]$).
At high demand ($d{=}1.3$), queues decrease at 80\% ($-0.282$,
$[-0.336, -0.234]$) but increase at 100\% ($+0.078$, $[0.041, 0.124]$).
The same request-state inputs can thus reduce queues under one evaluation
condition and increase them under another.
All simultaneous intervals include zero; these estimates establish a
local pattern, not a grid-wide request benefit.

A specific condition illustrates why the factorial split matters.
At $d{=}1.3$ and 80\% penetration, mean queues for
$(\text{Q}_{00}, \text{S}_{10}, \text{R}_{01}, \text{F}_{11})$ are
$3.143$, $2.808$, $3.164$, and $2.936$~vehicles.
The Full-minus-Queue diagonal difference is $-0.207$~veh, which looks
favorable by itself.
The factorial decomposition yields $E_A = -0.282$~veh and
$E_B = +0.074$~veh ($E_A + E_B = -0.208$~veh).
State inputs and reward shaping push in opposite directions here.
The interaction is $I_{AB} = +0.107$~veh, but the diagonal alone cannot
identify it separately.
The aggregate comparison conceals both the opposing pathways and their
non-additivity.

Reward shaping yields weaker local evidence
(Fig.~\ref{fig:factorial_effects}(d)--(i)).
$E_B$ estimates range from $-0.04$ to $+0.14$~vehicles.
Pointwise intervals cross zero in 18 of 21 cells, with no
Holm-adjusted effects.
The interaction $I_{AB}$ spans $-0.09$ to $+0.16$~vehicles, with 17
intervals crossing zero and no Holm-adjusted effects.

In the six Holm-identified $E_A$ cells, stop time and travel time
match time-average queue in direction, with pointwise intervals
excluding zero.
Throughput differences are small, and their intervals generally cross
zero.
Omitting one training seed changes the sign in 5/21 cells for
$E_A$, 10/21 for $E_B$, and 7/21 for $I_{AB}$.
At nominal demand and 50\% penetration, the range between training-seed
means spans 2.10~veh for State-only and 2.08~veh for Full.
Single-checkpoint comparisons do not reliably represent these local
effects.

The secondary approval-rate analysis shows that the request inputs
change policy behavior across the 18 nonzero-penetration cells.
The pooled summary aggregates the 18 cellwise factorial approval-rate
effects.
Request-state inputs reduce approval rate by
$-25.7$ percentage points (pointwise 95\% CI $[-34.4, -16.6]$\,pp;
negative in all 18 cells).
Request-reward shaping increases approval rate by $+23.9$\,pp
($[+14.7, +32.3]$\,pp; positive in all 18 cells).
Their interaction is $+22.5$\,pp ($[+3.8, +41.9]$\,pp; positive in all
18 cells).
The factors therefore alter request-serving behavior even though their
queue effects lack simultaneous support.
Request compliance and network-level queue reduction are distinct
control objectives.

Queue adaptation accounts for the observed stable performance advantage; request
augmentation explains conditional changes in policy behavior.
State effects vary with operating condition and training realization,
whereas reward and interaction effects show no comparable pattern.

\section{Discussion and Conclusion}
A plausible mechanism for the sign reversals is competition between
advance request information and aggregate queue feedback. Requests can
reveal arrivals before queues form.
Under low-demand evaluation conditions, sparse arrivals make request cues
informative before stop-line queues form.
Under heavier traffic, queue measurements provide a stronger aggregate
signal.
An individual vehicle request can then either reinforce or conflict
with network-level queue balancing, creating mixed state effects within
the same demand level.
Selecting only the nearest vehicle on each lane further compresses the
information added at high penetration. Recent connected max-pressure
analysis likewise treats partial connectivity through an observation
condition rather than penetration alone~\cite{Tan2026CVMP}.

This behavior--performance separation has a direct design consequence.
State visibility changes what the controller can infer; reward shaping
changes which actions learning favors. Combining them can improve a
single aggregate score while hiding the mechanism and the objective
being served. The same distinction arises when human expertise enters
robot learning through intervention and reward channels
\cite{Jin2026ISARC,Jin2026AEI}. For signal control, a more precise next
step is an information gate that admits request cues when queues cannot
yet reveal the approaching demand, while keeping request service and
network delay as separately reported objectives.

The evidence is bounded to one isolated, simulated intersection with
ideal communication; RL rankings can change with sensing assumptions
and non-stylized layouts~\cite{Ault2021RESCO}.
All policies are trained at the common nominal
condition; the sign reversals therefore describe the deployment value
of request augmentation under operating-condition shift, not policies
re-optimized for every cell. Penetration also changes car-following
behavior~\cite{Talebpour2016}, and five training seeds cannot fully map
optimization variability. Packet loss, latency, site-calibrated demand,
and coordinated networks remain open tests of the mechanism.

Across the tested grid, queue feedback supplies the reproducible
advantage over conventional control. Connected-vehicle requests alter
behavior, but their queue value depends on the information already
present in the adaptive state and on the incentive introduced during
training. The results suggest that communication value depends less on
penetration alone than on whether requests reveal control-relevant
information absent from the queue state.

\bibliographystyle{IEEEtran}
\bibliography{references}

\end{document}